\documentclass[cameraready]{Interspeech}

\title{Convolutional Dynamic Rotary Positional Encoding}

\author[affiliation={1}, orcid=0009-0000-8998-1279]{Euijin}{Hong}
\author[affiliation={2}, orcid=0000-0001-6973-4801]{Meng-Chun}{Zhang}

\address{
    $^1$ Carnegie Mellon University, United States \\
    $^2$ University of Pittsburgh, United States
}

\email{ehong@andrew.cmu.edu, MEZ141@pitt.edu}


\usepackage{comment}
\usepackage{multirow}
\usepackage{float}

\usepackage{bm}

\usepackage{graphicx}

\begin{document}

\maketitle

\begin{abstract}
    Rotary Position Embedding (RoPE) is a strong alternative to relative positional encoding in modern automatic speech recognition (ASR) encoder models. However, its discrete, uniformly-spaced chronological index is misaligned with the continuous, semantic nature of speech features. We propose Convolutional Dynamic RoPE (CD-RoPE), a dynamic positional encoding complementing Branchformer's attention path by warping the rotary temporal index conditioned on local acoustic context via a lightweight depthwise-separable convolution. Additive position modulation preserves RoPE's harmonic structure, enabling continuous input-dependent shifts. CD-RoPE achieves consistent WER improvements over RelPos on Branchformer across all LibriSpeech test sets with 2.2M fewer parameters. 
    Targeted robustness evaluation on Speech Robust Bench (SRB) confirms that CD-RoPE's advantage is strongest under temporal perturbations, validating the temporal warping mechanism.

\end{abstract}

\section{Introduction}

Positional encoding mechanisms for transformer-based ASR encoders, such as RelPos \cite{dai2019transformer} and RoPE \cite{su2024roformer}, assume discrete, uniformly-spaced integer indices, which is an assumption misaligned with the continuous and semantically elastic nature of speech features. RoPE encodes position through rotation in a complex plane, providing an effective relative inductive bias. However, its rigid chronological index treats every frame as equidistant, ignoring the variable information density across speech segments. Furthermore, recent work \cite{zhang2025benchmarking} has shown that RoPE can diverge during ASR training, highlighting the need for more robust positional encoding. RelPos partially alleviates this rigidity through learnable relative biases, but relies on linear projections that are less expressive for capturing temporal dynamics in continuous-domain features.

Self-supervised models (wav2vec 2.0 \cite{baevski2020wav2vec}, HuBERT \cite{hsu2021hubert}, WavLM \cite{chen2022wavlm}) use convolutional features as input-dependent positional encodings. However, these embeddings are highly correlated with the input, cannot preserve the magnitude of the original feature, and are only applied at the first layer. CD-RoPE addresses all three limitations through multiplicative integration via RoPE's rotation mechanism, applied independently at every layer.

We propose Convolutional Dynamic RoPE (CD-RoPE), a dynamic positional encoding that warps RoPE's temporal index conditioned on local acoustic context via a lightweight depthwise-separable convolution. A bounded, input-conditioned shift $\Delta t$ is added to the base integer index before multiplication by the inverse frequencies, preserving RoPE's harmonic structure, 
since the inverse frequencies remain pure outer multipliers of the shifted index, leaving the frequency spectrum itself unperturbed 
while enabling continuous and input-dependent temporal repositioning.

CD-RoPE is particularly well-suited to Branchformer \cite{peng2022branchformer}, whose attention path processes global context without intermediate convolutional layers. Unlike Conformer \cite{gulati2020conformer} and E-Branchformer \cite{kim2023branchformer}, which incorporate convolution modules that implicitly provide local temporal context within or adjacent to the attention computation, Branchformer's attention branch operates without such convolutional context. The depthwise-separable convolution in CD-RoPE fills this gap, providing complementary local temporal modeling directly within the positional encoding.

We empirically demonstrate that CD-RoPE achieves consistent WER improvements over RelPos on Branchformer across all LibriSpeech \cite{panayotov2015librispeech} evaluation sets while using 2.2M fewer parameters. 
Targeted evaluation on Speech Robust Bench \cite{shahspeech} further validates the temporal warping mechanism, with the largest improvements observed under temporal perturbations.

\section{Related Works}

\subsection{Static Positional Encoding}\label{sec:Static Positional Encoding}
The original Transformer architecture \cite{vaswani2017attention} is inherently permutation-equivariant and relies on absolute sinusoidal positional encodings added directly to the input embeddings to retain sequence order. Subsequent models, such as BERT \cite{devlin2019bert}, demonstrated that absolute positional embeddings could be fully parameterized and learned during training. However, absolute encodings fail to generalize to sequence lengths unseen during training and struggle to represent the distance between tokens explicitly.

Relative Positional Encodings \cite{shaw2018self} were introduced to resolve this, modeling the pairwise distances between tokens, a concept heavily refined in Transformer-XL (RelPos) \cite{dai2019transformer}. More recently, Rotary Position Embedding (RoPE) \cite{su2024roformer} bridged the gap between absolute and relative formulations by multiplying the query and key representations with an orthogonal rotation matrix in a complex plane. Although RoPE provides a highly effective relative inductive bias, these static methods share a fundamental limitation: they rely strictly on a rigid, discrete chronological integer index ($t \in \mathbb{Z}$), completely agnostic to the underlying semantic or acoustic elasticity of the input signal. 
ALiBi \cite{press2022train} replaces positional parameters with a static, linearly decaying attention bias; while effective for length extrapolation, this fixed approach cannot model input-dependent temporal dynamics.

\subsection{Input-dynamic Positional Encoding}\label{sec:Input-dynamic Positional Encoding}

To move beyond static grid assumptions, recent literature in Natural Language Processing (NLP) and Computer Vision (CV) has explored input-dynamic positional encodings. In CV, Conditional Positional Encodings for Vision Transformers (CPVT) \cite{chu2023conditional} introduced a Positional Encoding Generator (PEG) to dynamically generate encodings conditioned on the local visual neighborhood. In NLP, Positional Encoding via Token-Aware Phase Attention \cite{wang2025positional} proposed a mechanism to learn position phase conditioned on token representations for language modeling.

More recently, dynamic adaptations of RoPE have emerged. Context-aware Rotary Position Embedding (CARoPE) \cite{veisi2025context} utilizes a linear projection to modulate the frequency of the rotation based on input dependencies. Similarly, Selective Rotary Position Embedding \cite{movahedi2025selective} introduces an input-conditioned RoPE mechanism designed specifically for gated linear attention models. Furthermore, ComRoPE \cite{yu2025comrope} parameterizes the rotational mechanism with trainable commuting angle matrices to improve positional robustness and length extrapolation.

Despite these advancements in text and vision, applying input-conditioned positional encodings remains heavily under-explored in speech and audio modalities. Furthermore, existing dynamic RoPE methods in NLP typically modulate the frequency or phase angle directly. In contrast, our proposed CD-RoPE modulates the temporal index itself, physically warping the time domain while preserving the crucial harmonic consistency between low and high rotational frequencies necessary for acoustic modeling.

\subsection{Convolutional Positional Encoding}\label{sec:Convolutional Positional Encoding}

In the audio domain, convolutions have long been utilized to inject local temporal awareness into otherwise permutation-invariant architectures. Wav2vec 2.0 \cite{baevski2020wav2vec} successfully replaced explicit absolute positional embeddings with a convolutional feature encoder, using grouped convolutions to implicitly model relative positional information directly from the raw audio waveform. Similarly, the Conformer architecture \cite{gulati2020conformer} intercalates convolution modules between self-attention layers to capture local, fine-grained acoustic patterns, effectively acting as an implicit relative positional encoding. 
E-Branchformer \cite{kim2023branchformer} achieves strong ASR via enhanced branch merging, but its convolutions extract general features rather than providing explicit positional modulation. Alternatively, Zipformer \cite{yao2024zipformer} bypasses positional encoding entirely, modeling temporal dynamics through variable-ratio resolution reduction.

While CPVT \cite{chu2023conditional} demonstrated the efficacy of convolutional positional encoding generators in vision, CD-RoPE uniquely adapts this concept for the speech modality. By utilizing a depthwise-separable 1D convolution as an acoustic and semantic edge detector, CD-RoPE merges the local feature-extraction strengths of convolutional models 
with the rigorous multiplicative phase-shifting properties of RoPE. This allows the model to explicitly learn continuous temporal shifts ($\Delta t$) rather than simply adding a learned vector to the residual stream. This is particularly relevant for architectures like Branchformer, where the attention path processes global context without intermediate convolutional layers.

\section{Methodology}
\subsection{Preliminaries}\label{sec:Preliminaries}

Transformer architecture relies on self-attention mechanisms that are permutation-equivariant, inherently lacking the ability to process sequential order. RoPE addresses this by encoding absolute positional information through rotation matrices in a complex plane. For a given token representation at chronological time step $t \in \mathbb{Z}_{\geq 0}$, 
the features are divided into pairs, and each pair $i \in [0, d/2)$ is rotated by an angle $\Theta_{t,i}$ strictly defined as:

\begin{equation}
\label{eq:RoPE}
\Theta_{t,i} = t \cdot \theta_i = t \cdot b^{-2i/d}
\end{equation}

where $d$ is the hidden dimension and $b$ is a pre-defined base frequency (typically 10,000). Although RoPE effectively injects relative positional inductive bias, it relies on a discrete, static integer index $t$, assuming that every sequential token represents an identical and inflexible duration within the semantic space.

\subsection{Convolutional Dynamic Rotary Positional Embedding}\label{sec:CD-RoPE}

\begin{figure}[H]
  \centering
  \includegraphics[width=\linewidth]{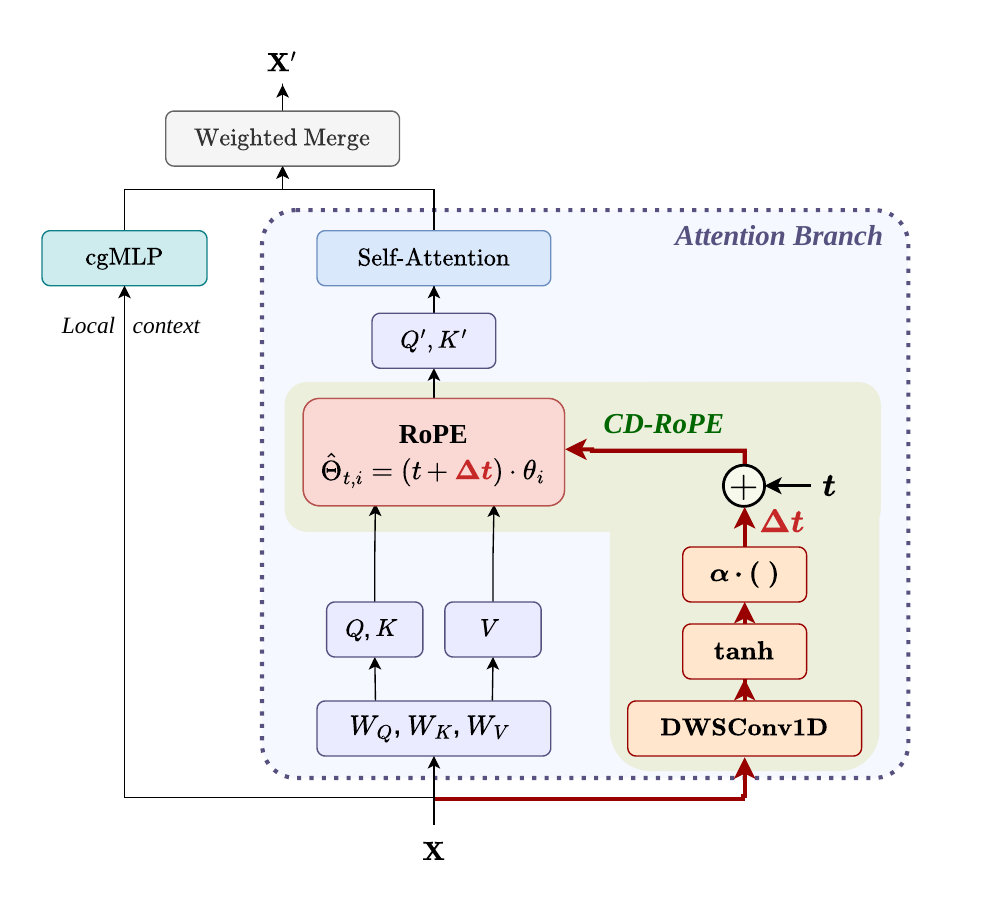}
  \caption{CD-RoPE architecture in the Branchformer encoder. A continuous positional shift $\Delta t$ is computed from the input using depthwise separable convolution (DWSConv1D), tanh, and scaling. This modifies the standard rotary angle to $\hat{\Theta}_{t,i} = (t + \Delta t) \cdot \theta_i$ for queries and keys, injecting input-conditioned temporal context into the attention branch parallel to the cgMLP branch.}
  \label{fig:cdrope_architecture}
\end{figure}

Instead of relying on a static, chronological, and discrete integer index $t$, our proposed CD-RoPE (Figure \ref{fig:cdrope_architecture}) dynamically computes a continuous positional shift $\Delta t$ conditioned on the input feature that contains rich acoustic context. We add the learned time-shift $\Delta t$ to the absolute position index $t$ before multiplying by the inverse frequencies $\theta $:

\begin{equation}
\label{eq:CD-RoPE}
\hat{\Theta}_{t, i} = (t + \Delta t_{t, i}) \cdot \theta_i
\end{equation}

The design choice of additive modulation on the time domain is intentional, in order to preserve the harmonic consistency, thus creating a more robust dynamic positional shifting. 
Because the inverse frequency $\theta_i$ operates as an outer multiplier, the physical properties of the rotation are preserved.
This mechanism dynamically warps the underlying temporal grid while preserving the phase relationships required for preserving robust acoustic information. 
We observed that modulating $\Delta t$ is more stable than directly modulating $\Delta \theta$, where the latter caused numerical instability and divergence during early training epochs.
We use harmonic consistency to direct that the inverse-frequency spectrum $\theta_i$ enters only as an outer multiplier of the shifted index \eqref{eq:CD-RoPE}, so the geometric properties of rotational frequencies across bands are left unperturbed and high-frequency bands continue to rotate proportionally faster than low-frequency ones. Because $|\Delta t_{t,i}| \leq 1$, the additive index shift contributes a per-band angular perturbation bounded by $\theta_i$, whereas modulating the frequency directly replaces $\theta_i$ with $\theta_i + \Delta \theta_i$ and injects a position-growing term $t\cdot\Delta\theta_i$. 

To extract the positional shift $\Delta \mathbf{t} \in \mathbb{R}^{B \times T \times d/2}$ from the acoustic context, we utilize a depthwise-separable 1D convolution over the time dimension of the input feature $\mathbf{X} \in \mathbb{R}^{B \times T \times d_{model}}$. Here, the dimensionality of $\Delta \mathbf{t}$ is set to $d/2 $ since RoPE operates on pairs of dimensions, requiring $d/2$ shift values. 
To ensure that the position shift does not overlap with base time steps $\mathbf{t}$ and to prevent potential temporal collapse (where positions merge to a single scalar), the predicted shift is bounded as $\Delta t \in [-1, 1]$ via a hyperbolic tangent (tanh) activation. For training stability, the output is scaled by a ReZero-style \cite{bachlechner2021rezero} learnable parameter $\alpha$:

\begin{equation}
\label{eq:deltat}
    \Delta \mathbf{t} = \alpha \cdot \tanh(\text{Conv1D}(\mathbf{X}))
\end{equation}

Here, $\Delta \mathbf{t} \in \mathbb{R}^{B \times T \times d/2}$ represents a continuous time-warp. For example, a local shift of $\Delta t = -0.2$ allows the model to effectively pull an input feature 20\% of a frame backward in time, aligning it with its latent semantic sequence, prior to the self-attention operation.

In standard Transformer implementations, the hidden dimension $d$ of
query and key representations are split into $H$ attention heads prior
to applying RoPE, forcing every feature across all heads at step $t$ to
share an identical temporal coordinate. An alternative design would
compute $\Delta t$ directly per-head in the lower-dimensional head space
($d_{head} = d/H$). CD-RoPE instead computes the positional shift across
the full d-dimensional embedding before head splitting, reducing to
$d/2$ shift values via the depthwise-separable convolution. This design
choice is motivated by the fact that the full-dimensional convolution
operates over a richer feature space, capturing cross-feature temporal
correlations that would be inaccessible within the narrower per-head
view ($d_{head} = 64$ in our configuration vs. $d = 512$). As a result, each
of the $d/2$ positional shifts can be informed by the complete local
acoustic context rather than a single head's subspace. After head
splitting, different heads receive different subsets of these shifts,
naturally enabling per-head temporal diversity without requiring
independent per-head computation.

\section{Experiments}

\subsection{LibriSpeech ASR}
We train and evaluate transformer-based ASR models on the LibriSpeech dataset \cite{panayotov2015librispeech}, which consists of 960 hours of labeled speech. We train the models on the dataset corpus of concatenating `train-clean-100', `train-clean-360', and `train-other-500'. We evaluate the models on `dev-clean', `test-clean', and `test-other' datasets. We utilize the SpeechBrain toolkit \cite{ravanelli2021speechbrain} to incorporate the proposed method into existing ASR transformer models and launch experiments.

We apply CD-RoPE to Branchformer \cite{peng2022branchformer}, a transformer-based ASR encoder whose parallel MLP-attention architecture processes local and global context through separate branches. We compare the proposed positional encoding method with the well-established RelPos \cite{dai2019transformer} as a baseline. 
We do not include vanilla RoPE as a baseline because prior work \cite{zhang2025benchmarking} reports training divergence of RoPE on Conformer-based ASR, and we observed similar instability in our preliminary experiments. Since vanilla RoPE fails to converge to a usable model under these training conditions, direct comparison is uninformative. 
All models are trained from scratch with identical architectures and hyperparameters, varying only the positional encoding type. 
The detailed configurations are as follows. We compare RelPos (109.8M parameters) and CD-RoPE (107.6M parameters), consisting of 18 encoder layers and 6 decoder layers, following the standard SpeechBrain Branchformer recipe. Both models use encoder modules of model dimension 512, 8 heads, FFN expansion factor of 4, and GELU activation in the FFN. 
Also, all models share the same decoder and language model (LM) architectures. 
We also matched to use the same hyperparameters for training across the models, including the gradient accumulation steps of 8, allowing the global batch size to exceed 128. 
We followed the hyperparameter settings as initialized in the SpeechBrain toolkit, and the exhaustive list of hyperparameters can be found in the published recipes \cite{ravanelli2021speechbrain}. 

For CD-RoPE module, we select depthwise-separable convolution
with kernel size 9,  
tanh bounding, and ReZero-style scaling \cite{bachlechner2021rezero} throughout the experiment.
We select kernel size 9 based on preliminary sweeps conducted on the smaller train-clean-100 subset (100h), which showed minimal
WER variation among $k \in \{7, 9, 11\}$ (Table \ref{tab:kernel_size}), suggesting the method
is robust to this hyperparameter. The main experiments (Table \ref{tab:results}) use
the full 960h training set.
We use tanh bounding and ReZero-style learnable gating parameter, consistent with the stability analysis in Section \ref{sec:CD-RoPE}.

\begin{table}[H]
  \caption{Kernel size ($k$) sweep for CD-RoPE depthwise convolution, evaluated on LibriSpeech test-clean. WER (\%) $\downarrow$. All models are trained on the train-clean-100 subset (100h), a smaller-scale
preliminary experiment used to select $k$, separate from the full 960h
training used in the main results (Table~\ref{tab:results}).}
  \label{tab:kernel_size}
  \centering
  \setlength{\tabcolsep}{4.5pt}
  \begin{tabular}{cccccc}
    \toprule
    \bm{$k$}   & {5}    & {7}    & {9}    & {11}   & {13}   \\
    \midrule
    \textbf{WER}   & 5.67 & 5.47 & 5.44 & 5.44 & 5.60 \\
    \bottomrule
  \end{tabular}
\end{table}

\subsection{Speech Robust Bench}

To evaluate robustness of varying positional encoding methods and demonstrate the temporal warping mechanism of CD-RoPE, we use Speech Robust Bench (SRB) \cite{shahspeech}, a comprehensive benchmark of 114 types of input perturbations for ASR. We select 9 perturbations spanning temporal (tempo up/down, speed up/down), spectral (resample, pitch up/down), and noise (Gaussian, environmental) categories, targeting perturbation types most relevant to CD-RoPE's temporal warping mechanism. Perturbation severities 2 (moderate-level) and 4 (extreme-level), are utilized for evaluating temporal perturbation while only severity 2 is used for evaluating on spectral and noise categories, since temporal perturbation is relatively more significant compared to other perturbation types. SRB evaluation uses the perturbed LibriSpeech test-clean set with 
LM rescoring during beam search. We use consistent decoding across all evaluations to ensure direct comparability with the evaluation results of LibriSpeech ASR. 
Overall, we rigorously evaluate the performance of CD-RoPE and RelPos-based Branchformer models across three LibriSpeech test splits and 13 SRB conditions (4 temporal perturbations × 2 severities + 5 non-temporal perturbations × 1 severity), thus 16 evaluation settings in total.

\section{Results}

\begin{table}[t] %
\centering
\caption{Branchformer WER (\%)$\downarrow$ on LibriSpeech and Speech Robust Bench. LibriSpeech and SRB use CTC/Attn joint decoding with LM rescoring (beam 66). \textbf{Bold} indicates the better result where both models have data. $\dagger$\,=\,all models exceed 50\% WER.}
\label{tab:results}
\renewcommand{\arraystretch}{1.05}
\newlength{\datacol}
\settowidth{\datacol}{$\dagger$\textbf{00.00}}
\addtolength{\datacol}{6pt}
\resizebox{\columnwidth}{!}{%
\begin{tabular}{@{}c l
  >{\centering\arraybackslash}p{\datacol}
  >{\centering\arraybackslash}p{\datacol}
  >{\centering\arraybackslash}p{\datacol}
  >{\centering\arraybackslash}p{\datacol}@{}}
\toprule
& \textit{LibriSpeech}
  & \multicolumn{2}{c}{\textbf{RelPos} {\scriptsize(109.8M)}}
  & \multicolumn{2}{c}{\textbf{CD-RoPE} {\scriptsize(107.6M)}} \\
\cmidrule(lr){3-4} \cmidrule(lr){5-6}
& dev-clean    & \multicolumn{2}{c}{2.02} & \multicolumn{2}{c}{\textbf{1.96}} \\
& test-clean   & \multicolumn{2}{c}{2.17} & \multicolumn{2}{c}{\textbf{2.13}} \\
& test-other   & \multicolumn{2}{c}{5.07} & \multicolumn{2}{c}{\textbf{4.95}} \\
\midrule
& \textit{SRB (test-clean)}
  & {Sev.\,2}
  & {Sev.\,4}
  & {Sev.\,2}
  & {Sev.\,4} \\
\cmidrule(lr){3-4} \cmidrule(lr){5-6}
\multirow{4}{*}{\rotatebox[origin=c]{90}{\scriptsize Temporal}}
  & Tempo$\downarrow$
    & 2.29 & 4.00
    & \textbf{2.13} & \textbf{3.38} \\
  & Tempo$\uparrow$
    & 2.95 & 10.73
    & \textbf{2.85} & \textbf{8.63} \\
  & Slowdown
    & 2.44 & $\dagger$\textbf{51.98}
    & \textbf{2.31} & $\dagger$54.39 \\
  & Speedup
    & 5.34 & $\dagger$75.69
    & \textbf{4.87} & $\dagger$\textbf{72.98} \\
\midrule

& \textit{SRB (test-clean)}
  & \multicolumn{2}{c}{Sev.\,2}
  & \multicolumn{2}{c}{Sev.\,2} \\
  \cmidrule(lr){3-4} \cmidrule(lr){5-6}
\multirow{3}{*}{\rotatebox[origin=c]{90}{\scriptsize Spectral}}
  & Resample
    & \multicolumn{2}{c}{2.23}
    & \multicolumn{2}{c}{\textbf{2.19}} \\
  & Pitch$\uparrow$
    & \multicolumn{2}{c}{3.12}
    & \multicolumn{2}{c}{\textbf{3.08}} \\
  & Pitch$\downarrow$
    & \multicolumn{2}{c}{\textbf{3.55}}
    & \multicolumn{2}{c}{3.62} \\
\midrule
\multirow{2}{*}{\rotatebox[origin=c]{90}{\scriptsize Noise}}
  & Gaussian
    & \multicolumn{2}{c}{2.47}
    & \multicolumn{2}{c}{\textbf{2.37}} \\
  & Environ.
    & \multicolumn{2}{c}{\textbf{2.74}}
    & \multicolumn{2}{c}{2.87} \\
\bottomrule
\end{tabular}%
}
\end{table}

\subsection{LibriSpeech ASR Results}

Table~\ref{tab:results} compares the word error rate (WER) result of the models applying CD-RoPE against the RelPos \cite{dai2019transformer} baseline on LibriSpeech dev-clean/test-clean/test-other. All our evaluation results are rounded to 2 decimal places.

CD-RoPE reduces WER from 2.02\% → 1.96\% (dev-clean), 2.17\% → 2.13\% (test-clean), and 5.07\% → 4.95\% (test-other) over RelPos on  Branchformer, while using 2.2M fewer parameters. Here, the CD-RoPE module adds approximately 2.5M parameters in total (depthwise + pointwise convolution weights plus the scalar $\alpha$), which is 2.2M less compared to the 4.7M parameters required by RelPos's learnable relative position matrix.
We attribute CD-RoPE's effectiveness on Branchformer to the absence of intermediate convolution in its attention path, where the depthwise-separable convolution in CD-RoPE provides complementary local temporal context that Branchformer's parallel branch structure does not otherwise supply.
McNemar's test on utterance-level correct/incorrect predictions (Table \ref{tab:mcnemar_test_other}) shows the improvement is statistically significant on test-other (p=0.043, with 205 discordant pairs favoring CD-RoPE versus 165 favoring RelPos), where acoustic conditions are the most challenging. 

\begin{table}[th]
  \caption{McNemar's test contingency table for the \texttt{test-other} split. Utterances compared: 2939, Discordant pairs: 370, McNemar statistic: 4.11, P-value: 0.0426.}
  \label{tab:mcnemar_test_other}
  \centering
  \begin{tabular}{ c c c }
    \toprule
    & \textbf{CD-RoPE correct} & \textbf{CD-RoPE wrong} \\
    \midrule
    \textbf{RelPos correct} & $1470$ & $165$ \\
    \textbf{RelPos wrong}   & $205$  & $1099$ \\
    \bottomrule
  \end{tabular}
\end{table}

\subsection{Speech Robust Bench Results}\label{sec:Speech Robust Bench Results}

To validate that CD-RoPE's temporal warping mechanism provides genuine representational benefits beyond clean-data WER, we evaluate on a targeted subset of Speech Robust Bench \cite{shahspeech}. At moderate perturbation (severity 2), CD-RoPE improves over RelPos on 7 of 9 perturbations, with all four temporal perturbations showing improvement (Table \ref{tab:results}). Largest gains were observed on speedup (-0.47 absolute reduction) and slowdown (-0.13), while spectral perturbations show smaller improvements (resample -0.04, pitch up -0.04), and noise perturbation gains are mixed (Gaussian -0.10, environmental +0.13).

At severity 4 for slowdown and speedup, all models exceed 50\% WER, indicating near-complete recognition failure. Direct comparisons at this level are uninformative, as absolute differences dominantly reflect noise rather than genuine architectural capability.
The exceptions are tempo perturbations, where models remain functional: CD-RoPE shows its largest advantage on tempo up (8.63 vs 10.73, -2.10 absolute, 19.6\% relative reduction) and tempo down (3.38 vs 4.00, -0.62 absolute). 

The pattern that CD-RoPE's advantage concentrates on temporal perturbations, especially those that directly alter the temporal spacing of speech frames, is consistent with the architectural hypothesis: the learned $\Delta t$ shifts enable adaptive repositioning when temporal structure is distorted.

\section{Conclusion}

In this work, we introduce CD-RoPE, a positional encoding method that extracts continuous semantic information from the incoming hidden representations of the transformer, translates into a continuous positional time shift $\Delta t$, and seamlessly integrates continuous dynamic positional offsets to the transformer by rotation. We empirically demonstrate that CD-RoPE achieves consistent WER improvements on Branchformer across all LibriSpeech evaluation sets while using 2.2M fewer parameters than RelPos. 
Targeted robustness evaluation on Speech Robust Bench further validates the temporal warping mechanism, with CD-RoPE showing its largest advantages under temporal perturbations where adaptive repositioning is most beneficial.

Our evaluation is intentionally confined to Branchformer to isolate the temporal-warping mechanism from confounding intermediate convolutions, ensuring observed gains are attributable to the positional encoding rather than added convolutional capacity. Establishing whether the gains transfer to architectures with built-in convolution (Conformer, E-Branchformer), to large self-supervised encoders, and to corpora with higher acoustic variability and out-of-domain conversational speech, is left to future work.
In addition, a formal ablation of individual components is deferred to an extended version of this work.  
We also acknowledge the following limitations: (a) evaluation on a single dataset with a single seed, and 
(b) the lack of a direct mechanistic interpretability analysis on the learned $\Delta t$, although the consistency of improvements across all three evaluation splits and temporal perturbation on SRB suggests systematic architectural effect and its temporal warping nature. 

\section{Acknowledgments}

The authors thank the anonymous reviewers and area chairs for their careful reading and constructive feedback, which improved the clarity and rigor of this manuscript.

\section{Generative AI Use Disclosure}
In accordance with ISCA policy, the authors disclose that Generative AI tools were utilized during the preparation of this manuscript strictly for editing, refining, and polishing the written text to improve clarity and readability. No Generative AI tool was used to produce any significant portion of the manuscript's core content, experimental design, or scientific findings, nor is any AI tool listed as a co-author. All co-authors assume full responsibility and accountability for the original ideas, results, and overall content presented in this paper, and all authors have explicitly consented to its submission.

\bibliographystyle{IEEEtran}
\bibliography{mybib}

@article{vaswani2017attention,
  title={Attention is all you need},
  author={Vaswani, Ashish and Shazeer, Noam and Parmar, Niki and Uszkoreit, Jakob and Jones, Llion and Gomez, Aidan N and Kaiser, {\L}ukasz and Polosukhin, Illia},
  journal={Advances in neural information processing systems},
  volume={30},
  year={2017}
}

@inproceedings{devlin2019bert,
  title = {{BERT}: Pre-Training of Deep Bidirectional Transformers for Language Understanding},
  author={Devlin, Jacob and Chang, Ming-Wei and Lee, Kenton and Toutanova, Kristina},
  booktitle={Proceedings of the 2019 conference of the North American chapter of the association for computational linguistics: human language technologies, volume 1 (long and short papers)},
  pages={4171--4186},
  year={2019}
}

@inproceedings{shaw2018self,
  title={Self-attention with relative position representations},
  author={Shaw, Peter and Uszkoreit, Jakob and Vaswani, Ashish},
  booktitle={Proceedings of the 2018 Conference of the North American Chapter of the Association for Computational Linguistics: Human Language Technologies, Volume 2 (Short Papers)},
  pages={464--468},
  year={2018}
}

@inproceedings{dai2019transformer,
  title={{Transformer-XL}: Attentive language models beyond a fixed-length context},
  author={Dai, Zihang and Yang, Zhilin and Yang, Yiming and Carbonell, Jaime G and Le, Quoc and Salakhutdinov, Ruslan},
  booktitle={Proceedings of the 57th annual meeting of the association for computational linguistics},
  pages={2978--2988},
  year={2019}
}

@article{su2024roformer,
  title = {{RoFormer}: Enhanced Transformer with Rotary Position Embedding},
  author={Su, Jianlin and Ahmed, Murtadha and Lu, Yu and Pan, Shengfeng and Bo, Wen and Liu, Yunfeng},
  journal={Neurocomputing},
  volume={568},
  pages={127063},
  year={2024},
  publisher={Elsevier}
}

@inproceedings{chu2023conditional,
  title={Conditional Positional Encodings for Vision Transformers},
  author={Chu, Xiangxiang and Tian, Zhi and Zhang, Bo and Wang, Xinlong and Shen, Chunhua},
  booktitle={The Eleventh International Conference on Learning Representations}, 
  year={2023}
}

@article{wang2025positional,
  title={Positional Encoding via Token-Aware Phase Attention},
  author={Wang, Yu and Shen, Sheng and Munos, R{\'e}mi and Zhan, Hongyuan and Tian, Yuandong},
  journal={arXiv preprint arXiv:2509.12635},
  year={2025}
}

@article{veisi2025context,
  title={Context-aware rotary position embedding},
  author={Veisi, Ali and Fartoot, Delaram and Amirzadeh, Hamidreza},
  journal={arXiv preprint arXiv:2507.23083},
  year={2025}
}

@article{movahedi2025selective,
  title={Selective Rotary Position Embedding},
  author={Movahedi, Sajad and Carstensen, Timur and Afzal, Arshia and Hutter, Frank and Orvieto, Antonio and Cevher, Volkan},
  journal={arXiv preprint arXiv:2511.17388},
  year={2025}
}

@inproceedings{yu2025comrope,
  title={{ComRoPE}: Scalable and robust rotary position embedding parameterized by trainable commuting angle matrices},
  author={Yu, Hao and Jiang, Tangyu and Jia, Shuning and Yan, Shannan and Liu, Shunning and Qian, Haolong and Li, Guanghao and Dong, Shuting and Yuan, Chun},
  booktitle={Proceedings of the Computer Vision and Pattern Recognition Conference},
  pages={4508--4517},
  year={2025}
}

@article{baevski2020wav2vec,
  title={wav2vec 2.0: A framework for self-supervised learning of speech representations},
  author={Baevski, Alexei and Zhou, Yuhao and Mohamed, Abdelrahman and Auli, Michael},
  journal={Advances in neural information processing systems},
  volume={33},
  pages={12449--12460},
  year={2020}
}

@inproceedings{gulati2020conformer,
  title     = {{Conformer: Convolution-augmented Transformer for Speech Recognition}},
  author    = {Anmol Gulati and James Qin and Chung-Cheng Chiu and Niki Parmar and Yu Zhang and Jiahui Yu and Wei Han and Shibo Wang and Zhengdong Zhang and Yonghui Wu and Ruoming Pang},
  year      = {2020},
  booktitle = {{Interspeech 2020}},
  pages     = {5036--5040},
  doi       = {10.21437/Interspeech.2020-3015},
  issn      = {2958-1796},
}

@inproceedings{panayotov2015librispeech,
  title = {{LibriSpeech}: An {ASR} Corpus Based on Public Domain Audio Books},
  author={Panayotov, Vassil and Chen, Guoguo and Povey, Daniel and Khudanpur, Sanjeev},
  booktitle={2015 IEEE international conference on acoustics, speech and signal processing (ICASSP)},
  pages={5206--5210},
  year={2015},
  organization={IEEE}
}

@article{ravanelli2021speechbrain,
  title={{SpeechBrain}: A general-purpose speech toolkit},
  author={Ravanelli, Mirco and Parcollet, Titouan and Plantinga, Peter and Rouhe, Aku and Cornell, Samuele and Lugosch, Loren and Subakan, Cem and Dawalatabad, Nauman and Heba, Abdelwahab and Zhong, Jianyuan and others},
  journal={arXiv preprint arXiv:2106.04624},
  year={2021}
}

@inproceedings{peng2022branchformer,
  title={Branchformer: Parallel mlp-attention architectures to capture local and global context for speech recognition and understanding},
  author={Peng, Yifan and Dalmia, Siddharth and Lane, Ian and Watanabe, Shinji},
  booktitle={International Conference on Machine Learning},
  pages={17627--17643},
  year={2022},
  organization={PMLR}
}

@article{hsu2021hubert,
  title = {{HuBERT}: Self-Supervised Speech Representation Learning by Masked Prediction of Hidden Units},
  author={Hsu, Wei-Ning and Bolte, Benjamin and Tsai, Yao-Hung Hubert and Lakhotia, Kushal and Salakhutdinov, Ruslan and Mohamed, Abdelrahman},
  journal={IEEE/ACM transactions on audio, speech, and language processing},
  volume={29},
  pages={3451--3460},
  year={2021},
  publisher={IEEE}
}

@article{chen2022wavlm,
  title = {{WavLM}: Large-Scale Self-Supervised Pre-Training for Full Stack Speech Processing},
  author={Chen, Sanyuan and Wang, Chengyi and Chen, Zhengyang and Wu, Yu and Liu, Shujie and Chen, Zhuo and Li, Jinyu and Kanda, Naoyuki and Yoshioka, Takuya and Xiao, Xiong and others},
  journal={IEEE Journal of Selected Topics in Signal Processing},
  volume={16},
  number={6},
  pages={1505--1518},
  year={2022},
  publisher={IEEE}
}

@article{zhang2025benchmarking,
  title={Benchmarking Rotary Position Embeddings for Automatic Speech Recognition},
  author={Zhang, Shucong and Parcollet, Titouan and van Dalen, Rogier and Bhattacharya, Sourav},
  journal={arXiv preprint arXiv:2501.06051},
  year={2025}
}

@inproceedings{shahspeech,
title = "Speech robust bench: A robustness benchmark for speech recognition",
author = "Shah, \{Muhammad A.\} and David Solans and Heikkil{\"a}, \{Mikko A.\} and Bhiksha Raj and Nicolas Kourtellis",
year = "2025",
pages = "27465--27491",
booktitle = "13th International Conference on Learning Representations, ICLR 2025",
}

@inproceedings{bachlechner2021rezero,
  title={{ReZero} is all you need: Fast convergence at large depth},
  author={Bachlechner, Thomas and Majumder, Bodhisattwa Prasad and Mao, Henry and Cottrell, Gary and McAuley, Julian},
  booktitle={Uncertainty in artificial intelligence},
  pages={1352--1361},
  year={2021},
  organization={PMLR}
}

@inproceedings{kim2023branchformer,
  title={{E-Branchformer}: Branchformer with enhanced merging for speech recognition},
  author={Kim, Kwangyoun and Wu, Felix and Peng, Yifan and Pan, Jing and Sridhar, Prashant and Han, Kyu J and Watanabe, Shinji},
  booktitle={2022 IEEE Spoken Language Technology Workshop (SLT)},
  pages={84--91},
  year={2023},
  organization={IEEE}
}

@inproceedings{press2022train,
  author    = {Ofir Press and Noah A. Smith and Mike Lewis},
  title     = {Train Short, Test Long: Attention with Linear Biases
               Enables Input Length Extrapolation},
  booktitle = {Proc. Int. Conf. Learn. Represent. (ICLR)},
  year      = {2022}
}

@inproceedings{yao2024zipformer,
  author    = {Zengwei Yao and Liyong Guo and Xiaoyu Yang and Wei Kang
               and Fangjun Kuang and Yifan Yang and Zengrui Jin
               and Long Lin and Daniel Povey},
  title     = {Zipformer: A Faster and Better Encoder for
               Automatic Speech Recognition},
  booktitle = {Proc. Int. Conf. Learn. Represent. (ICLR)},
  year      = {2024}
}

\end{document}